\documentclass[aps,prb,twocolumn,superscriptaddress]{revtex4-2}
\usepackage{graphicx}
\usepackage{dcolumn}
\usepackage{bm}
\usepackage{booktabs}
\usepackage{amssymb}
\usepackage{hyperref}
\hypersetup{
    colorlinks=true,
    citecolor=blue, 
    linkcolor=blue, 
    urlcolor=blue   
}

\begin{document}

\preprint{APS/123-QED}

\title{MCNN-QMTE: Multi-Scale Convolutional Neural Network via Quantum Multi-Depth Tree-Structured Encoding}

\author{Dongmei Wei}
\affiliation{School of Computer Engineering, Jiangsu Ocean University, Lianyungang 222005, China}

\author{Hanxiu Xu}
\affiliation{School of Computer Engineering, Jiangsu Ocean University, Lianyungang 222005, China}

\author{Xuezheng Xu}
\affiliation{School of Computer Engineering, Jiangsu Ocean University, Lianyungang 222005, China}

\author{Junxiang Wang}
\affiliation{School of Computer Engineering, Jiangsu Ocean University, Lianyungang 222005, China}

\author{Cancan Chen}
\affiliation{School of Computer Engineering, Jiangsu Ocean University, Lianyungang 222005, China}

\author{Jia Luo}
\affiliation{Interdisciplinary Faculty of Science and Engineering, Shimane University, Shimane 690-8504, Japan}
\affiliation{College of Economics and Management, Beijing University of Technology, Beijing 100124, China}
\affiliation{Chongqing Research Institute, Beijing University of Technology, Chongqing 401121, China}

\author{Jiaying Wu}
\thanks{Contact author: \texttt{jiaying@jou.edu.cn}} 
\affiliation{School of Computer Engineering, Jiangsu Ocean University, Lianyungang 222005, China}




\begin{abstract}
With the rapid development of deep learning in computer vision, image classification puts forward higher demands on feature extraction from models. Convolutional Neural Networks (CNNs) struggle to effectively capture the hierarchical structural information in image data due to their fixed kernel sizes and limited receptive fields. Moreover, existing quantum CNNs still face challenges with noise accumulation and training difficulties when deployed on Noisy Intermediate-Scale Quantum (NISQ) devices. Therefore, we propose a Multi-Scale Convolutional Neural Network via Quantum Multi-Depth Tree-Structured Encoding (MCNN-QMTE). The QMTE is designed by constructing binary trees of various depths in parallel, which significantly improves the ability for this model to capture nonlinear features and cross-scale relational information in images. Meanwhile, the MCNN is introduced to remarkably develop the ability of this model to represent spatial features in images. Furthermore, the quantum circuit requires only four qubits, making it highly suitable for NISQ devices. Experimental results show that MCNN-QMTE achieves the validation accuracies of 99.51\%, 94.36\%, and 87.73\%, significantly outperforming prevalent models. This paper presents a practical framework for implementing a hybrid quantum-classical model in NISQ environment for visual tasks.
\end{abstract}

\maketitle


\section{Introduction}

With the rapid developments of computer vision driven by deep learning, image classification has placed higher demands on the feature representation ability of the models. Convolutional Neural Networks (CNNs), relying on local connections, weight sharing, and hierarchical feature extraction, have become the mainstream frameworks for image recognitions. Since the advent of the ImageNet dataset \cite{ref1}, CNNs such as AlexNet and ResNet have continuously pushed the upper limit of image classification performance \cite{ref2}. However, deep learning relies on classical computing and suffers from the difficulty of optimizing high-dimensional parameter spaces. It remains a major challenge to accurately explore nonlinear relationships and hierarchical semantic information when images are increasingly complex and high-dimensional \cite{ref3}. Therefore, there is an urgent need to explore new computational paradigms for optimizing feature representations.

Quantum computing depends on the mechanisms of quantum superposition and entanglement, which overcomes the performance bottlenecks of the classical von Neumann architecture. In the Noisy Intermediate-Scale Quantum (NISQ) era, Quantum Machine Learning (QML) has rapidly emerged as an important interdisciplinary field \cite{ref4}, where lightweight Variational Quantum Circuits (VQCs) exhibit excellent feature representations and parameter efficiencies. On this basis, Quantum Convolutional Neural Networks (QCNNs) \cite{ref5} and Quantum Deep Convolutional Neural Networks (QDCNNs) \cite{ref6} were developed for processing visual tasks. Grant et al. \cite{ref7} proposed a Hierarchical Quantum Classifier (HQC) and demonstrated the effectiveness of its tree-like quantum representations. Meanwhile, the hybrid quantum-classical networks such as Hybrid Quantum Neural Network with Parallel Quantum Circuits (HQNN-PQCs) have been proven to show the potential of quantum-enhanced learning in image classification \cite{ref8}.

The deployments of QCNNs and their hybrid models on NISQ devices remains limited by numerous factors, where single-scale feature extractions are often employed, resulting in difficulties in capturing both local details and global structural information simultaneously. Additionally, some hierarchical quantum coding methods utilize tree structures of fixed depth, which can only model features at a single level, making it difficult to adequately represent the hierarchical relationships between different granularity levels \cite{ref9}. Meanwhile, a quantum multiview kernel learning method with local information to fuse cross-view features has been proposed to effectively capture complex data structures \cite{ref51}. However, QCNNs rely on deep quantum circuits and numerous qubits, which significantly increases the computational cost \cite{ref10}. Therefore, it has become a pressing issue to efficiently achieve multi-scale feature extraction and hierarchical quantum representation with limited quantum resources in the current QML field. 

To address the above issues, we propose a Multi-Scale Convolutional Neural Network via Quantum Multi-Depth Tree-Structured Encoding (MCNN-QMTE). First, a QMTE is designed to model multi-granularity hierarchical semantics by constructing a multi-depth tree structure. Second, the MCNN and QMTE are fused to extract spatial features with classical multi-scale convolution and to mine nonlinear feature correlations through quantum structure. Finally, a lightweight quantum circuit for NISQ hardware is presented. The main contributions are summarized as follows.

\begin{enumerate}
\item We design the QMTE by building a multi-depth binary tree structure with parameterized quantum gates, which achieves nonlinear feature fusion at multiple granularity levels and enhances the ability to capture hierarchical semantic associations in images.
\item We further introduce the MCNN to extract multi-scale spatial features, thereby significantly strengthening the feature representation ability.
\item We provide shallow quantum circuits with four qubits, highly tailored for NISQ devices.
\end{enumerate}

The rest of this paper is organized as follows. Section~\ref{sec:relatedwork} reviews related work. Section~\ref{sec:method} details the main structure and algorithm process of MCNN-QMTE. In Section~\ref{sec:experimental}, the experimental setups and results are presented to illustrate the performance for MCNN-QMTE. Finally, Section~\ref{sec:conclusion} gives a conclusion.

\section{Related Work}
\label{sec:relatedwork}
\subsection{Quantum Hierarchical Feature Encoding}
Hierarchical Feature Aggregation (HFA) is a mainstream architectural design strategy for improving the representational ability of quantum models, which draws from the concept of hierarchical modeling in deep learning. Compared to single-layer tiled quantum encoding \cite{ref11}, HFA fuses local features to generate global semantics in a bottom-up manner and uncovers nonlinear relationships in data \cite{ref12}. The value of HFA in deep learning has been summarized in the review literature. Inspired by this, Grant et al. \cite{ref7} proposed a Hierarchical Quantum Classifier (HQC), where Tree Tensor Networks (TTNs) are adopted for quantum classification tasks. Feature aggregation is implemented layer by layer in quantum circuits based on tree-like structures to improve classification accuracy and reduce the number of qubits and gate depth. Wall et al. \cite{ref9} verified the representational advantages of tree structures in quantum feature learning. Subsequently, deep TTN was presented to efficiently capture high-order feature interactions via a tree-like topology \cite{ref13}.

In recent years, quantum models with hierarchical structures have gradually been extended to more complex application scenarios. Wu et al. \cite{ref14} proposed a Quantum-Assisted Hierarchical Fuzzy Neural Network (QA-HFNN), where quantum circuits are integrated with fuzzy inference mechanisms, exhibiting strong robustness in noisy environments. Meanwhile, Mitarai et al. \cite{ref15} leveraged the approximation ability of parameterized quantum circuits to design the internal node encoding of quantum trees. Havlíček et al. \cite{ref16} put forward a quantum-enhanced feature embedding scheme, offering a well-established encoding paradigm for the feature representation of quantum binary tree leaf nodes. In addition, Benedetti et al. \cite{ref17} provided the design principles for VQCs, where shared quantum circuits are employed in multi-depth tree structures. However, current hierarchical quantum models rely on fixed-depth binary trees, which are ill-suited for capturing multi-granularity feature distributions in images. Therefore, we propose a multi-depth parallel tree-based encoding to effectively solve this problem.

\subsection{Hybrid Quantum-Classical Feature Learning}
Hybrid quantum-classical learning frameworks have become the dominant paradigm in QML, but are constrained by the scale and noise levels of contemporary quantum hardware \cite{ref18}. These frameworks utilize classical neural networks for feature extraction and parameter optimization, while employing parametric quantum circuits to effectively capture nonlinear features. Specifically, McClean et al. \cite{ref19} extended a variational quantum computing framework to facilitate algorithmic improvements in hybrid quantum-classical models. Senokosov et al. \cite{ref8} proposed HQNN-PQCs, which replace some classical fully connected layers with parallel quantum circuits to significantly reduce the number of model parameters while maintaining high classification accuracy.

Gupta et al. \cite{ref20} proposed a Quantum Non-Local Neural Network (QNLNN), where quantum parallelism and entanglement are leveraged to capture long-range dependencies and reduce the quadratic complexity of classical non-local operations. Subsequently, Bayal et al. \cite{ref21} designed a Quantum-Enhanced Expressive Network (QEEN) which exploits quantum computing to achieve superior accuracy with an order-of-magnitude reduction in parameters compared to deep learning models. Liu et al. \cite{ref22} proposed a Lean Classical-Quantum Hybrid Neural Network (LCQHNN) to improve computational efficiency by optimizing the structure of quantum modules. Quantum principal component analysis was introduced to reveal eigenvectors and eigenvalues of low-rank density matrices with exponential speedup \cite{ref23}, and quantum kernel methods were developed to generalize support vector machines for quantum feature spaces \cite{ref24}. Despite the advancements mentioned above, existing hybrid models have only replaced the single-layer structures in neural networks, neither introducing multi-scale convolutions nor adopting multi-depth quantum tree structures \cite{ref25,ref26}. Drawing on the multi-scale feature fusion framework developed by Ciresan et al. \cite{ref27} for deep neural networks, we propose the MCNN-QMTE to address a void in this field.

\subsection{NISQ-Oriented Lightweight Quantum Convolutional Networks}
QCNNs are among the most representative methods in quantum vision learning. Cong et al. \cite{ref5} proposed a QCNN, which introduces convolution and pooling operations into quantum circuits to achieve efficient representation learning through hierarchical quantum feature extraction. Li et al. \cite{ref6} presented the QDCNN to apply quantum convolutional structures for image classification tasks, thereby demonstrating the feasibility of quantum feature extraction. In addition, Henderson et al. \cite{ref28} proposed the quanvolution network to construct quantum feature maps through random quantum circuits, which offers a new approach to quantum-enhanced classification of images.

As QML is increasingly applied to computer vision, the focus of current research has shifted to how to efficiently utilize quantum resources and deploy models on available hardware. Pesah et al. \cite{ref29} showed that a well-designed topological structure effectively mitigates the barren plateau and improves the stability of model training. MacCormack et al. \cite{ref30} proposed a branched QCNN to reduce the depth of individual branches with a multi-branch parallel quantum layout and minimise performance losses caused by decoherence. Moreover, Song et al. \cite{ref10} designed a resource-efficient QCNN by optimizing the layout of gate circuits, thereby significantly reducing the number of qubits. Meanwhile, some studies have reduced the resource overhead of quantum computing through strategies such as parameter structure optimizing \cite{ref31}, quantum feature encoding \cite{ref32}, and lightweight architectural designing \cite{ref33,ref34}. It is worth emphasizing that the current QCNNs generally run a complete quantum circuit independently for each input pixel, resulting in excessive circuit calls. To address this, we propose a node-sharing quantum encoding scheme based on a full-tree architecture.

\section{MCNN-QMTE}
\label{sec:method}
\begin{figure*}[!t]
\centering
\includegraphics[width=1.0\textwidth]{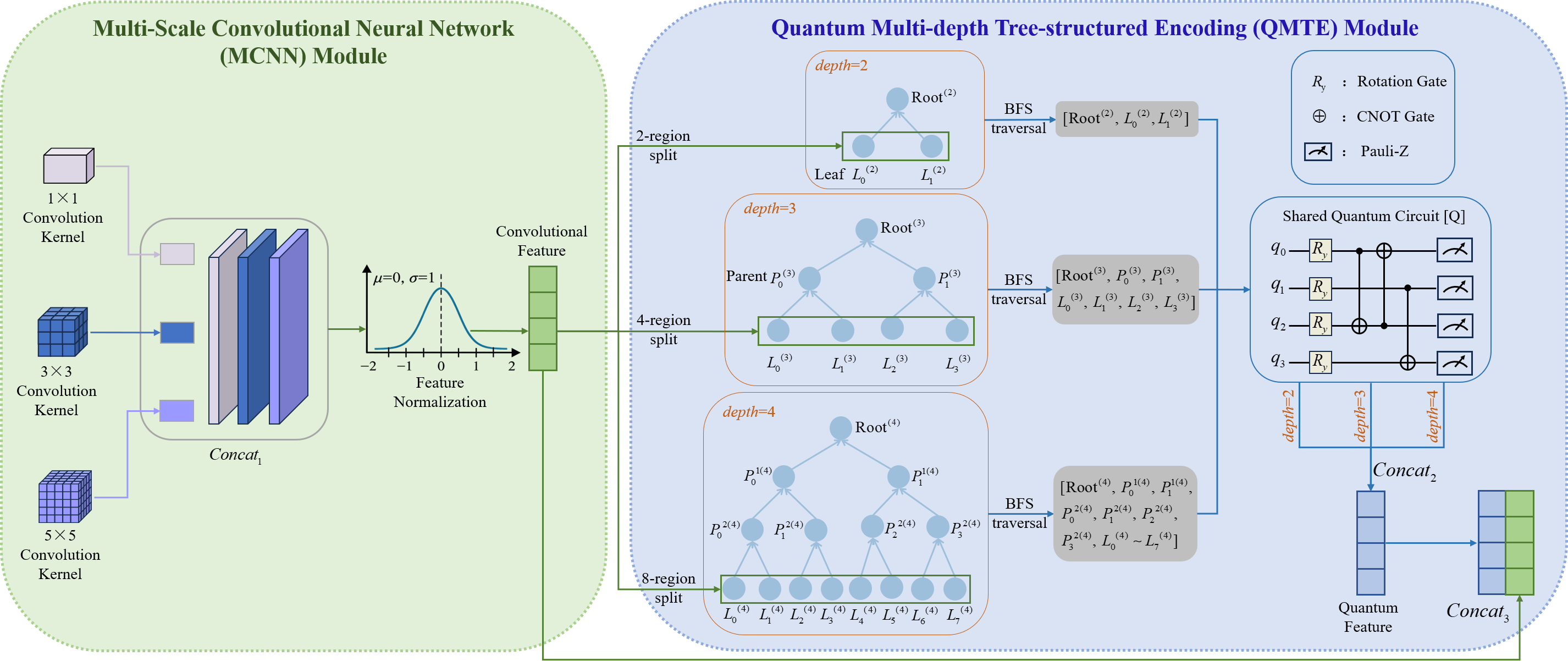}
\caption{Overall architecture flowchart of MCNN-QMTE. On the left, the MCNN adopts three convolution kernels to capture multi-scale image information for feature normalization. On the right, the QMTE constructs complete binary trees with three depths to perform hierarchical quantum encoding based on shared quantum circuits. The concatenation of original convolutional features and quantum embedding features fuses fine-grained spatial details and high-dimensional nonlinear semantics to yield comprehensive feature representations.}
\label{fig:arch}
\end{figure*}

As shown in Fig.~\ref{fig:arch}, the overall workflow is as follows. The raw images are fed through the MCNN to extract multi-receiver-field spatial features. Then, the feature map is flattened to a one-dimensional vector as inputs for the QMTE. For quantum trees with a fixed depth, they can only perform feature aggregation at a single granularity, and the existing quantum graph model frameworks lack multi-granularity parallel tree architectures \cite{ref35}. Three full binary trees of different depths are constructed by QMTE, which further performs encoding at each node through shared quantum circuits. The high-level semantic features from quantum branches are cascaded with the spatial features from classical convolutional branches, after which these are passed to a fully connected layer for  category prediction.

\subsection{MCNN}
Most CNNs employ the fixed-size convolutional kernels for feature extraction, where a fixed kernel size corresponds to a fixed receptive field. The small-sized convolutional kernels have a limited receptive field coverage, which only captures local texture and edge information between adjacent pixels. The large convolutional kernels are prone to losing fine-grained details, while they expand the receptive field and acquire overall structural information. Meanwhile, it leads to an exponential increase in parameters and a significant rise in computational cost to expand the receptive field by stacking more convolutional layers. Furthermore, deep-stacked architectures suffer from vanishing gradients and convergence issues during training. To address this, we introduce an Inception-style parallel multi-scale convolutional structure into the MCNN, enabling efficient extraction of the multi-level spatial features \cite{ref36,ref37}.

Represented as the input feature map $\boldsymbol{F}_{in}\in\mathbb{R}^{H\times W\times C}$, where $H$, $W$, and $C$ represent the height, width, and number of channels in the feature map. Three parallel convolution branches of kernel sizes of $1\times1$, $3\times3$, and $5\times5$ are constructed:
\begin{equation}
F_{m}=Conv_{k_m\times k_m}(\boldsymbol{F}_{in}),\quad m=1,2,3,
\label{eq:conv_branch}
\end{equation}
where $m$ is the branch index, $k_m$ denotes the kernel size of the corresponding branch, $Conv_{k_m\times k_m}(\cdot)$ represents convolution operation with specified kernel and $F_m$ is the output feature map of each branch.

Specifically, $1\times1$ convolution implements channel transformation and feature rearrangement. $3\times3$ convolution extracts medium local textures. $5\times5$ convolution increases the receptive field for capturing global contextual information.

The feature maps from each convolutional branch are then concatenated along the channel dimension to fuse multi-scale features. Multimodal fusion studies also indicate that concatenation preserves complementary features across branches: 
\begin{equation}
\boldsymbol{F}_{cat}=Concat(F_1,F_2,F_3),
\label{eq:concat_channel}
\end{equation}
where $Concat(\cdot)$ stands for channel dimension concatenation operation and $\boldsymbol{F}_{cat}$ is the concatenated feature'.

Then, the concatenated features are fed sequentially into the batch normalization layer and ReLU activation layer. Batch normalization standardizes the overall feature distribution and prevents abnormal shifts in feature values. Meanwhile, the ReLU activation function introduces the nonlinear transformation to enhance the ability of capturing complex feature relationships:
\begin{equation}
\boldsymbol{F}_{out}=ReLU\big(BN(\boldsymbol{F}_{cat})\big),
\label{eq:bn_relu_out}
\end{equation}
in which $BN(\cdot)$ enotes batch normalization, $ReLU(\cdot)$ implements nonlinear mapping and $\boldsymbol{F}_{out}$ represents the final multi-scale feature.

The multi-branch parallel architecture expands the receptive field through collaborative parallel pathways without stacking deep consecutive convolutional layers. This structural design effectively alleviates the issues of exponential parameter growth and gradient vanishing during the backpropagation phase in deep network training. After batch normalization, the numerical distribution of feature tensors becomes more stable, significantly suppressing the severe oscillations of rotation angle parameters in subsequent quantum encoding processes. This enhances the convergence stability of VQCs during optimization iterations. The generated two-dimensional multi-scale feature maps are flattened into one-dimensional vectors to eliminate spatial dimensions and then fed into the QMTE.

\subsection{QMTE}
The current mainstream hierarchical quantum classifiers include HQC \cite{ref7} and the quantum tensor network models \cite{ref38}. Both approaches employ the binary trees of fixed depth to perform feature aggregation. If a fixed tree depth is set, the features that is mapped to all leaf nodes will be fused only layer by layer The fixed tree depth prevents flexible adjustment of the feature aggregation granularity, leading to outcomes where either local texture is emphasized at the expense of global context, or global semantics are captured while fine-grained local details are lost. To address the representational limitations caused by fixed-depth tree structures, we propose the QMTE.

After flattening, the input vector is written as $\boldsymbol{x}=[x_1,x_2,...,x_D]$, where $D$ is vector dimension. Each element corresponds to a leaf node of the binary tree following the original pixel spatial order to preserve spatial adjacency. Three independent complete binary trees with depth set $\{2,3,4\}$ are constructed.

The hierarchical architecture employs complete binary trees of various depths to enable multi-scale feature aggregation. The depth-2 tree operates at the finest granularity, aggregating features from only a few adjacent leaf nodes to model pixel-wise local texture correlations. The depth-3 tree functions at an intermediate scale, integrating features across localized blocks to capture regional semantic dependencies and thereby balancing fidelity for fine-grained structures with broader contextual representation. And the depth-4 tree implements bottom-up fusion to achieve cross-regional feature fusion and explicitly model long-range global dependencies.

For arbitrary internal nodes $i$, the aggregation of paired child nodes is defined as:
\begin{equation}
h_i=f_\theta\big(h_{left(i)},h_{right(i)}\big),
\label{eq:node_aggregation}
\end{equation}
where $h_i$ denotes the fused feature of the current internal node, $h_{left(i)}$ and $h_{right(i)}$ correspond to feature values of its left and right child nodes and $f_\theta(\cdot)$ refers to the parameterized feature aggregation function.

We adopts a bottom-up approach with aggregation proceeding layer by layer from leaf nodes to the root node. Then, the nodes follow the Breadth-First Search (BFS) algorithm. When a complete sequence of nodes has been obtained through BFS, it is fed into a shared quantum circuit to complete the feature fusion. Nodes conduct feature compression and nonlinear fusion as various feature information converges toward the top-level root node, which leads to the outputs of global features at the root node from each tree. 

Ablation experiments demonstrate that using a single-depth tree structure alone results in significant performance degradation. However, a multi-depth parallel tree structure is capable of simultaneously extracting local, regional, and global multi-scale feature information, which complements the rotation-invariant variational quantum circuit design for image tasks \cite{ref39}.

\subsection{Shared Quantum Encoding Circuit}
 In this section, we employ a globally shared quantum encoding circuit to process all tree nodes for exploiting the representational advantages of quantum computing in high-dimensional feature spaces. All node features collected through BFS are fed into the unified circuit to complete the encoding process. The entire quantum encoding process consists of the data encoding layer, the parameterized rotation layer, the entanglement layer, and the measurement layer.

\textit{1) Data Encoding Layer:} Each tree node feature is encoded into a quantum state with the $R_y$ gate:
\begin{equation}
|\psi\rangle=\bigotimes_{i=0}^{n-1} R_{y}\left(\frac{h\cdot(i+1)\pi}{n}\right)|0\rangle,
\label{eq:ry_encode}
\end{equation}
where $|\psi\rangle$ denotes the encoded quantum state, $\bigotimes$ is the tensor product operation, $R_y$ is a single-qubit rotation gate around the Y-axis, $n$ is the total number of qubits in the circuit, $h$ is the input scalar value of current tree node and $|0\rangle$ is computational ground state.

\textit{2) Parameterized Rotation Layer:} A three-parameter rotation gate is applied to each qubit:
\begin{equation}
U_{rot}=\bigotimes_{i=0}^{n-1}Rot(\phi_i,\theta_i,\omega_i),
\label{eq:rot_unitary}
\end{equation}
in which $U_{rot}$ is the unitary transformation of the rotation layer, $Rot(\phi_i,\theta_i,\omega_i)$ is a single-qubit general rotation gate. $\phi_i,\theta_i$ and $\omega_i$ are three learnable angular parameters on the $i$-th qubit.

\textit{3) Entanglement Layer:} A critical factor influencing the ability of quantum circuits is the type of gates used \cite{ref40}. The CNOT gates are employed to establish entanglement between adjacent qubits:
\begin{equation}
U_{ent}=\prod_{i=0}^{n-2}CNOT(q_i,q_{i+1}),
\label{eq:cnot_entangle}
\end{equation}
here $U_{ent}$ is a unitary operator of the entanglement layer, $CNOT(q_i,q_{i+1})$ is a controlled-NOT gate with $q_i$ as the control qubit and $q_{i+1}$ as the target qubit.

\textit{4) Measurement Layer:} A Pauli-Z measurement is performed on the first qubit to extract the encoded node value:
\begin{equation}
h_i^{enc}=\langle\psi_{out}|Z_0|\psi_{out}\rangle,
\label{eq:z_measure}
\end{equation}
where $|\psi_{out}\rangle$ is output quantum state, $Z_0$ is the Pauli-Z observable acting on the first qubit, $\langle\cdot|\cdot|\cdot\rangle$ denotes quantum expectation calculation and $h_i^{enc}$ is the final real-valued encoded feature of node $i$.

The quantum encoding circuit designed is shared globally across all tree nodes, eliminating the need to construct separate circuit structures for nodes at different levels and depths. This parametric quantum circuit performs standardized quantum mappings on all node features obtained through BFS. The scheme avoids the parameter redundancy and computational overhead introduced by multiple independent circuits. It also fully exploits the higher-order nonlinear correlations inherent in classical image features, which strengthens the representation of high-dimensional and multi-granularity spatial semantic features.

\subsection{Multi-Depth Feature Fusion}
The features obtained from quantum tree encodings of different depths exhibit significant differences in semantic hierarchy, numerical distribution, and feature dimension. To overcome this limitation, we employ a channel concatenation approach to fuse multi-depth quantum tree features.

The symbol $e_k$ stands for the root feature output by the $k$-th parallel quantum tree and the concatenation expression for multi-depth quantum features is defined as:
\begin{equation}
\boldsymbol{E}=Concat(e_1,e_2,...,e_K),
\label{eq:tree_concat}
\end{equation}
here the total number $K$ of parallel binary trees is set as $K=3$, $Concat(\cdot)$ refers to channel-wise feature concatenation and $\boldsymbol{E}$ stands for the concatenated combined feature vector.

A single-layer MLP is adopted to unify the inconsistent dimension of concatenated features:
\begin{equation}
{e}_{tree}=MLP(\boldsymbol{E}),\quad {e}_{tree}\in\mathbb{R}^{128},
\label{eq:tree_mlp}
\end{equation}
where $MLP(\cdot)$ denotes linear projection through single fully-connected layer and ${e}_{tree}$ is the unified 128-dimensional quantum feature after multi-tree fusion. 

This lightweight fusion strategy reserves complete multi-granularity information and reduces the risk of overfitting. The standardized feature distribution also facilitates subsequent hybrid feature fusion between classical convolution and quantum representations.

\subsection{Feature Fusion and Classification}
Classical convolutional features extracted by MCNN are adept at capturing low-level spatial texture information, whilst quantum tree features possess excellent capabilities for representing higher-order abstract semantics. Concatenating these two types of features can maximally preserve their complementary information.

In this section, convolutional and quantum features are integrated with dimension-wise concatenation, which is expressed as follows:
\begin{equation}
\boldsymbol{f}_{fused}=\big[\boldsymbol{e}_{tree};\boldsymbol{f}_{conv}\big],
\label{eq:hybrid_fusion}
\end{equation}
in which $\boldsymbol{f}_{conv}$ denotes the multi-scale convolutional feature from the MCNN, $\boldsymbol{e}_{tree}$ is the unified fused quantum feature, $[\cdot;\cdot]$ represents feature concatenation along the channel dimension and $\boldsymbol{f}_{fused}$ is the final hybrid feature vector.

The fused feature is fed into the classification head to produce the category probability distribution:
\begin{equation}
\boldsymbol{p}=\mathrm{softmax}\big(\boldsymbol{W}\boldsymbol{f}_{fused}+\boldsymbol{b}\big),
\label{eq:softmax_pred}
\end{equation}
in which $\boldsymbol{W}$ and $\boldsymbol{b}$ are the trainable weight matrix and bias vector of the final dense layer, $\mathrm{softmax}(\cdot)$ normalizes the network output into a valid probability distribution and $\boldsymbol{p}$ is the predicted probability vector across all classes.

Subsequently, the cross-entropy loss is employed to guide the classification optimization process:
\begin{equation}
L_{\mathrm{ce}}=-\sum_i y_i \log p_i,
\label{eq:ce_loss}
\end{equation}
where $y_i$ denotes the ground-truth label of the sample, $p_i$ is the corresponding predicted probability and $L_{\mathrm{ce}}$ represents cross-entropy loss term.

The L2 regularization is applied to stabilize the optimization process and enhance the generalization ability of the model:
\begin{equation}
L=L_{\mathrm{ce}}+\lambda\|\theta\|^2,
\label{eq:total_loss}
\end{equation}
where $\lambda$ is the regularization coefficient, $\theta$ collects all classical convolution weights as well as trainable rotation angles inside variational quantum circuits and $\|\cdot\|^2$ calculates the L2 norm of parameter set.

This regularization method suppresses parametric divergence and alleviates the barren plateau problem commonly encountered in VQCs, thereby enhancing the generalization performance of hybrid quantum-classical networks. Beyond this, techniques for optimizing and regularizing PQC parameters also hold promise for broader applications, including quantum generative adversarial learning \cite{ref42}, unsupervised quantum clustering \cite{ref41}, and quantum machine unlearning \cite{ref52}.

\subsection{NISQ Adaptability Analysis}
The design of MCNN-QMTE alleviates the limitations of NISQ devices to a certain extent, while early supervised and unsupervised quantum algorithms provide the hardware-adaptive hybrid frameworks. Specifically, the evaluation is conducted from qubit requirements, circuit depth, and circuit invocation times.

\textit{1)\;Low qubit count}

A single quantum circuit execution requires only 4 qubits, which aligns well with the abilities of current NISQ devices.

\textit{2)\;Shallow circuit depth}

The variational layer depth is 2. The total circuit depth is 11. It can be executed within the coherence time of NISQ devices.

\textit{3)\;Reduced circuit invocation times}

Compared with conventional QNNs which execute a quantum circuit for each pixel. MCNN-QMTE reduces the number of circuit invocations by at least a factor of 28.

\section{Experimental Setup and Result Analysis}
\label{sec:experimental}
\subsection{Experiment Settings}
\textit{1) Datasets:}
This section systematically evaluates the classification performance of MCNN-QMTE through experiments conducted on MNIST \cite{ref43,ref44}, Fashion-MNIST \cite{ref33}, and CIFAR-10 \cite{ref45} datasets. MNIST dataset comprises 70,000 28×28-pixel grayscale handwritten digit images across 10 classes and serves as a simple benchmark dataset. Fashion-MNIST dataset comprises 70,000 28×28-pixel greyscale images of fashion items, exhibiting greater intra-class variability. The CIFAR-10 dataset comprises 60,000 32×32-pixel color images of natural scenes, featuring complex backgrounds and variations in pose, which represents more challenging real-world scenarios.

\textit{2) Hyperparameters:}
In terms of hyperparameter configuration, different settings have been applied to cater to the specific characteristics of each dataset. The hyperparameter configurations of MCNN-QMTE are listed in Table \ref{tab:hyperparameters}.

\begin{table*}[htbp]
\centering
\caption{Experimental Hyperparameter Settings}
\label{tab:hyperparameters}
\begin{tabular*}{\textwidth}{@{\extracolsep{\fill}}cccc}
\hline\hline
\textbf{Hyperparameter} & \textbf{MNIST} & \textbf{Fashion-MNIST} & \textbf{CIFAR-10} \\
\hline
Batch size      & 64    & 64    & 128 \\
Learning rate   & 0.001 & 0.001 & 0.0001 \\
Optimizer       & Adam  & Adam  & Adam \\
Training epochs & 50    & 100   & 150 \\
LR scheduler    & StepLR (\(\gamma=0.1\), step=20) & StepLR (\(\gamma=0.1\), step=30) & StepLR (\(\gamma=0.1\), step=50) \\
Weight decay    & \(1\times10^{-4}\) & \(1\times10^{-4}\) & \(5\times10^{-4}\) \\
Dropout rate    & 0.3 & 0.4 & 0.5 \\
\hline\hline
\end{tabular*}
\end{table*}

\textit{3) Evaluation Metrics:}
The classification performance is comprehensively evaluated using multiple evaluation metrics to assess the effectiveness from various perspectives for MCNN-QMTE. These metrics not only reflect the overall performance of a model but also reveal differences in its performance across different classes.

\begin{itemize}
    \item Accuracy
\end{itemize}

Accuracy is the most intuitive classification performance metric, defined as the percentage of correctly classified samples relative in proportion to the total number of samples. The formula is as follows:
\begin{equation}
\label{eq:accuracy}
\text{Accuracy} = \frac{TP + TN}{TP + TN + FP + FN},
\end{equation}
\noindent where \(TP\) denotes True Positive, \(TN\) denotes True Negative, \(FP\) denotes False Positive and \(FN\) denotes False Negative. Accuracy reflects the overall classification ability of the model on the entire test set, but it may be misleading under class-imbalanced conditions.

\begin{itemize}
    \item Precision
\end{itemize}

Precision measures the proportion of samples predicted to belong to a certain class that actually belong to that class. Precision is also known as the positive predictive value. For the \(i\)-th class, the calculation formula is:
\begin{equation}
\label{eq:precision}
\text{Precision}_i = \frac{TP_i}{TP_i + FP_i},
\end{equation}
\noindent where \(TP_i\) denotes the number of true positives for the \(i\)-th class (samples are predicted to be the \(i\)-th class and actually belong to the \(i\)-th class). \(FP_i\) denotes the number of false positives for the \(i\)-th class (samples are predicted as the \(i\)-th class and that do not actually belong to the \(i\)-th class).

\begin{itemize}
    \item Recall
\end{itemize}

Recall measures the proportion of samples that truly belong to a certain class and are correctly identified by the model. Recall is also known as sensitivity or true positive rate. For the \(i\)-th class, the calculation formula is:
\begin{equation}
\label{eq:recall}
\text{Recall}_i = \frac{TP_i}{TP_i + FN_i},
\end{equation}
\noindent where \(FN_i\) denotes the number of false negatives for the \(i\)-th class (samples are predicted not to be of the \(i\)-th class, but it actually belongs to the \(i\)-th class).

\begin{itemize}
    \item F1-Score
\end{itemize}

F1-Score is the harmonic mean of precision and recall, comprehensively considering both the precision and completeness of the model. For the \(i\)-th class, the calculation formula is:
\begin{equation}
\label{eq:f1_score}
\text{F1}_i = 2 \times \frac{\text{Precision}_i \times \text{Recall}_i}{\text{Precision}_i + \text{Recall}_i},
\end{equation}
\noindent where \(\text{Precision}_i\) represents the precision of the \(i\)-th class and \(\text{Recall}_i\) represents the recall of the \(i\)-th class.
\begin{itemize}
    \item Confusion Matrix
\end{itemize}

A confusion matrix is an \(N \times N\) matrix, where \(N\) denotes the number of classes. The element in the \(i\)-th row and \(j\)-th column represents the number of samples. The confusion matrix intuitively shows the classification performance of the model across all categories, which clearly indicates that classes are prone to be confused with each other. Analysis of the confusion matrix reveals the limitations of the model and offers guidance for future improvements.

\subsection{Experimental Results}

\begin{figure}[!t]
\centering
\includegraphics[width=1.0\linewidth]{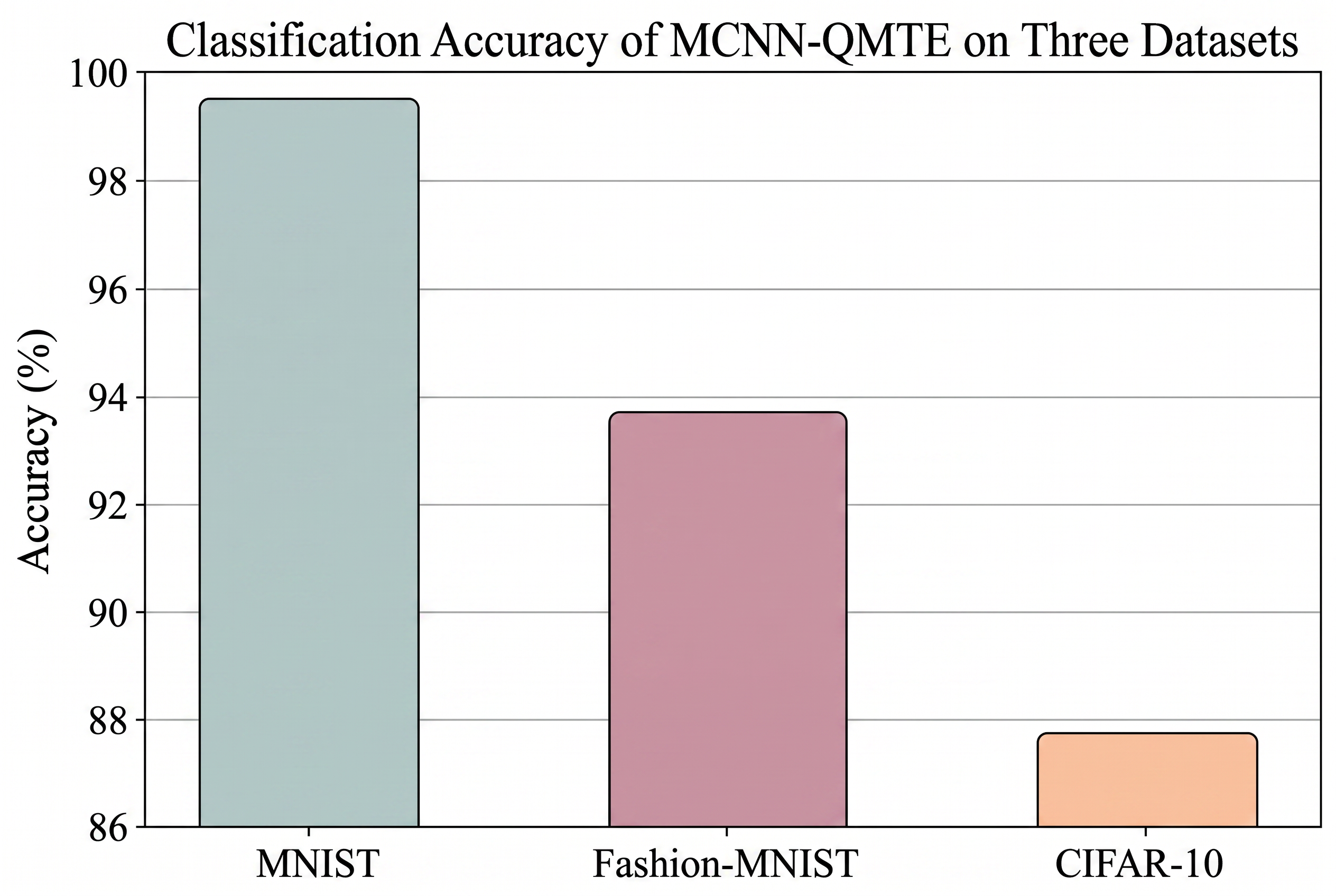}
\caption{Classification accuracy of MCNN-QMTE on MNIST, Fashion-MNIST, and CIFAR-10 datasets. This model achieves test accuracies of 99.51\%, 94.36\%, and 87.73\% on three datasets.}
\label{fig:classification_accuracy}
\end{figure}

The results in Fig. \ref{fig:classification_accuracy} show that MCNN-QMTE achieved excellent classification performance across all three datasets. On MNIST dataset, it achieved an accuracy of 99.51\%, demonstrating a high recognition precision for handwritten digits. On Fashion-MNIST dataset, it achieved an accuracy of 94.36\%, significantly outperforming the baseline model. On CIFAR-10 dataset, it achieved an accuracy of 87.73\%, demonstrating the effectiveness in complex and natural image classification tasks for the model.

\subsubsection{Detailed Results on MNIST Dataset}

\begin{figure}[!t]
\centering
\includegraphics[width=1.0\linewidth]{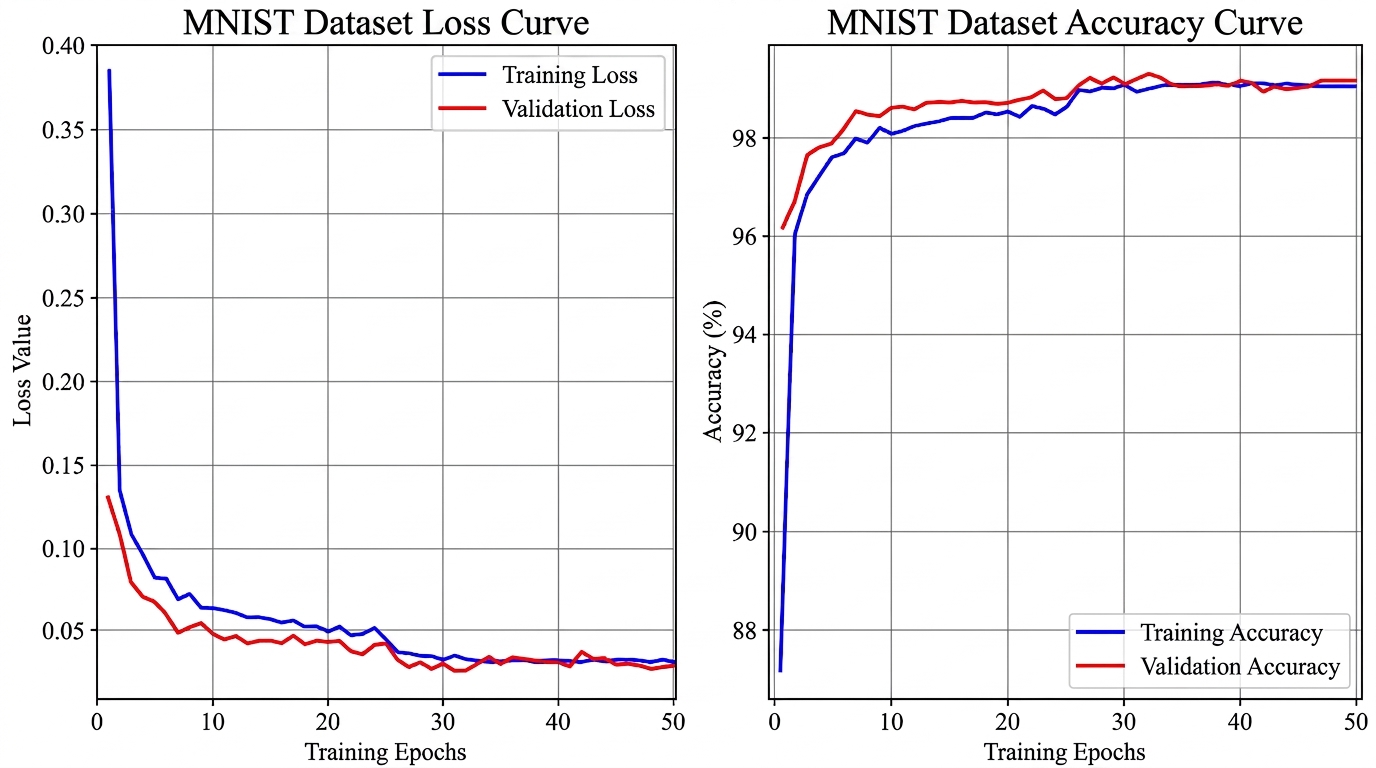}
\caption{Training curves of MCNN-QMTE on MNIST dataset including loss and accuracy curves for both training and validation sets within 50 training epochs.}
\label{fig:mnist_training_curves}
\end{figure}

From Fig. \ref{fig:mnist_training_curves}, it can be seen that the training process of MCNN-QMTE on MNIST dataset is very stable. Both training and validation losses converge quickly and stabilize within the first 10 epochs. The validation accuracy reaches its highest value of 99.51\% at the 32nd epoch and remains stable thereafter. The gap between the training accuracy and validation accuracy is extremely small, indicating that MCNN-QMTE does not suffer from overfitting and exhibits good generalization ability.

\begin{figure}[!t]
\centering
\includegraphics[width=1.0\linewidth]{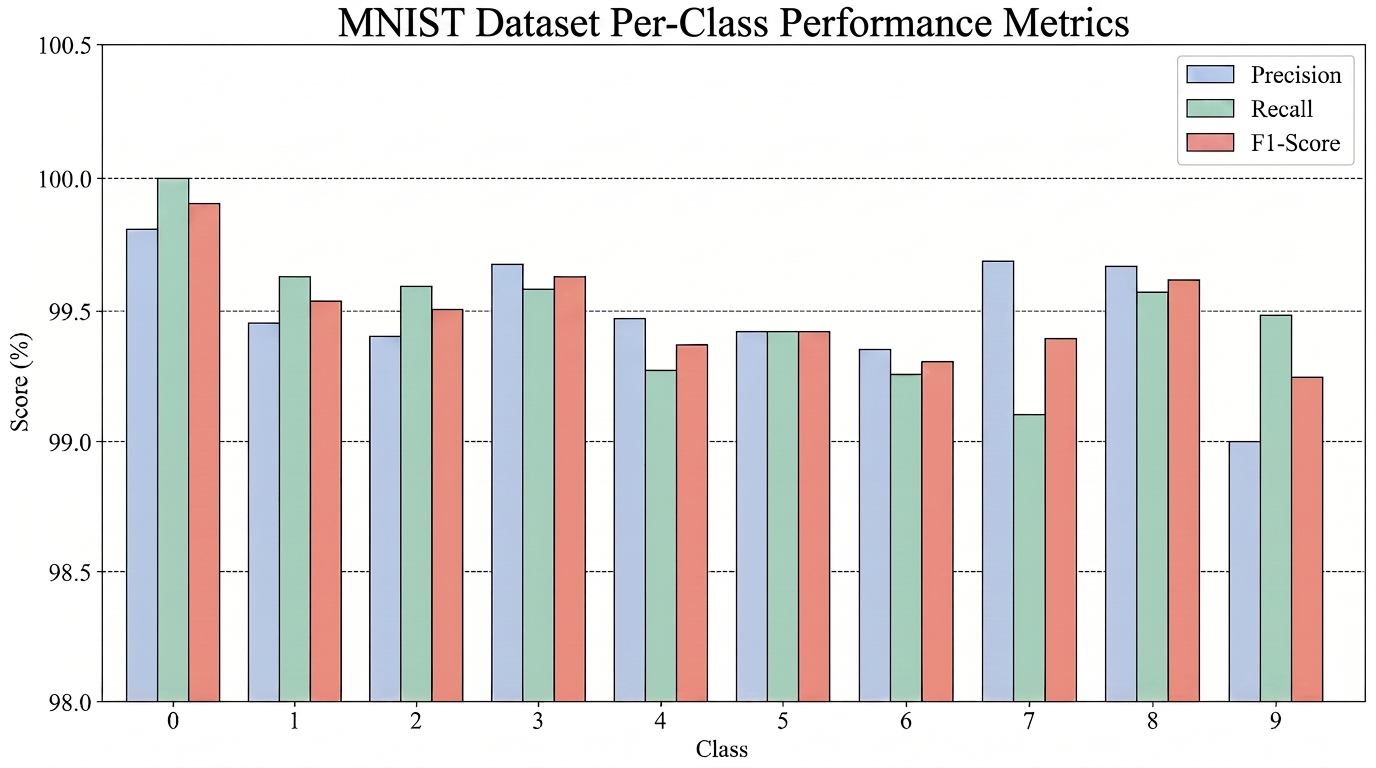}
\caption{Per-class performance metrics of MCNN-QMTE on MNIST dataset display precision, recall, and F1-score for digit categories 0 to 9.}
\label{fig:mnist_class_performance}
\end{figure}

Fig. \ref{fig:mnist_class_performance} and Table \ref{tab:mnist_class_metrics} show that MCNN-QMTE achieves excellent and balanced performance with precision, recall, and F1-score exceeding 99\% for all 10-digit classes. Specifically, the recall for digit 0 reaches 100\%, indicating that MCNN-QMTE perfectly identifies all samples of digit 0. The precision for digit 9 is relatively lower but still remains at a high level. The precision, recall, and F1-score of each category are highly consistent, which demonstrates that MCNN-QMTE has extremely balanced performance across different classes.

\renewcommand{\arraystretch}{1.25}
\setlength{\tabcolsep}{8pt}
\begin{table}[!t]
\centering
\caption{Detailed performance metrics of MCNN-QMTE for each class on MNIST dataset}
\label{tab:mnist_class_metrics}

\begin{tabular*}{\linewidth}{@{\extracolsep{\fill}}ccccc}
\hline\hline
\textbf{Class} & \textbf{Precision} & \textbf{Recall} & \textbf{F1-Score} & \textbf{\(N\)} \\
\hline
0 & 99.80\% & 100.00\% & 99.90\% & 980 \\
1 & 99.47\% & 99.65\% & 99.56\% & 1135 \\
2 & 99.42\% & 99.61\% & 99.52\% & 1032 \\
3 & 99.70\% & 99.60\% & 99.65\% & 1010 \\
4 & 99.49\% & 99.29\% & 99.39\% & 982 \\
5 & 99.44\% & 99.44\% & 99.44\% & 892 \\
6 & 99.37\% & 99.27\% & 99.32\% & 958 \\
7 & 99.71\% & 99.12\% & 99.41\% & 1028 \\
8 & 99.69\% & 99.59\% & 99.64\% & 974 \\
9 & 99.01\% & 99.50\% & 99.26\% & 1009 \\
\hline\hline
\end{tabular*}
\end{table}

\begin{figure}[!t]
\centering
\includegraphics[width=1.0\linewidth]{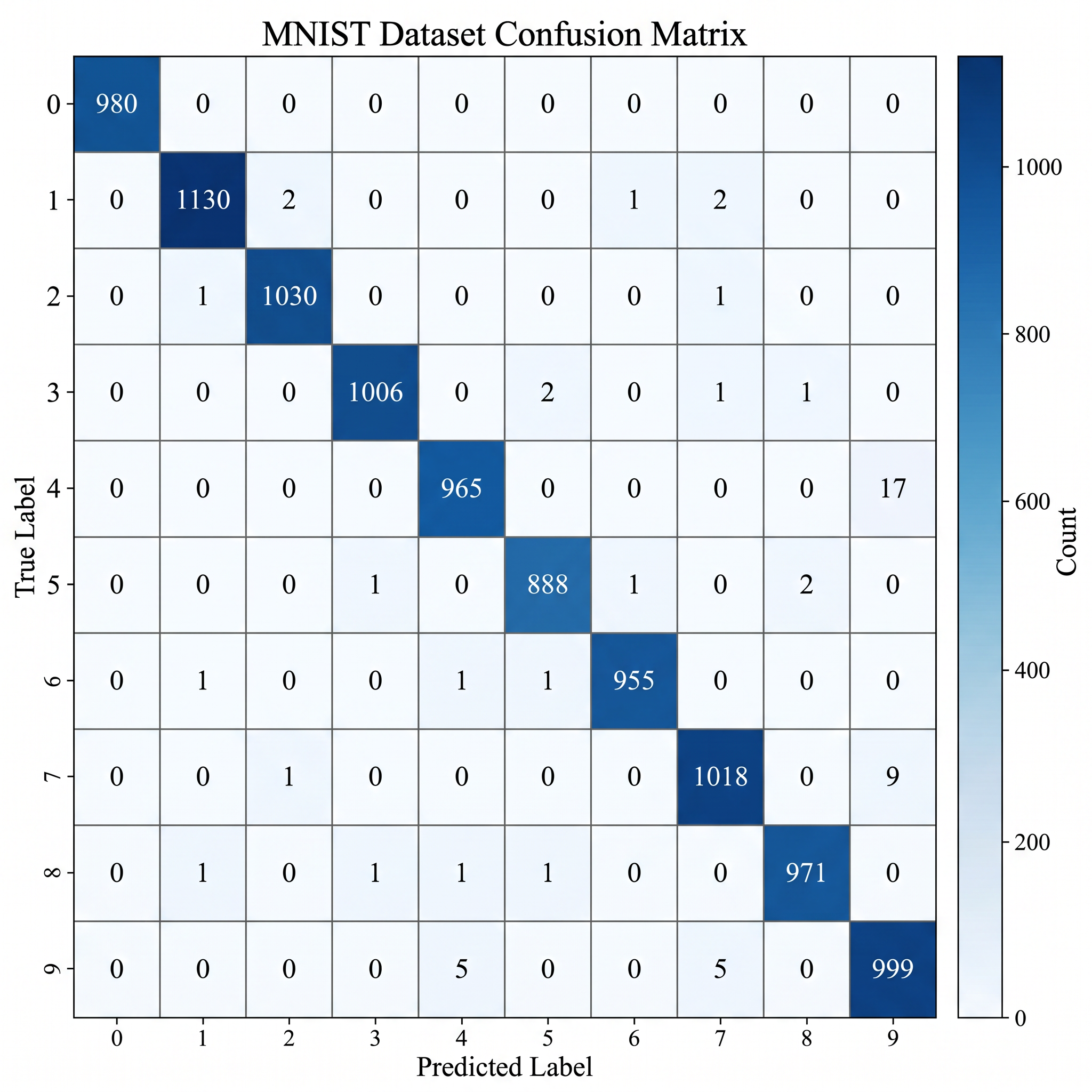}
\caption{Confusion matrix of MCNN-QMTE on MNIST dataset. Rows represent true digit labels and columns stand for predicted labels.}
\label{fig:mnist_confusion_matrix}
\end{figure}

As shown in Fig. \ref{fig:mnist_confusion_matrix}, the diagonal elements are significantly higher than the off-diagonal elements, which indicate high classification accuracy of MCNN-QMTE. Digit 0 achieves perfect classification. A small number of misclassifications mainly occur between visually similar digit pairs, such as 4 and 9, 3 and 5. The total number of misclassified samples is only 49, which proves that MCNN-QMTE has strong discriminative ability.

\subsubsection{Detailed Results on Fashion-MNIST Dataset}

\begin{figure}[!t]
\centering
\includegraphics[width=1.0\linewidth]{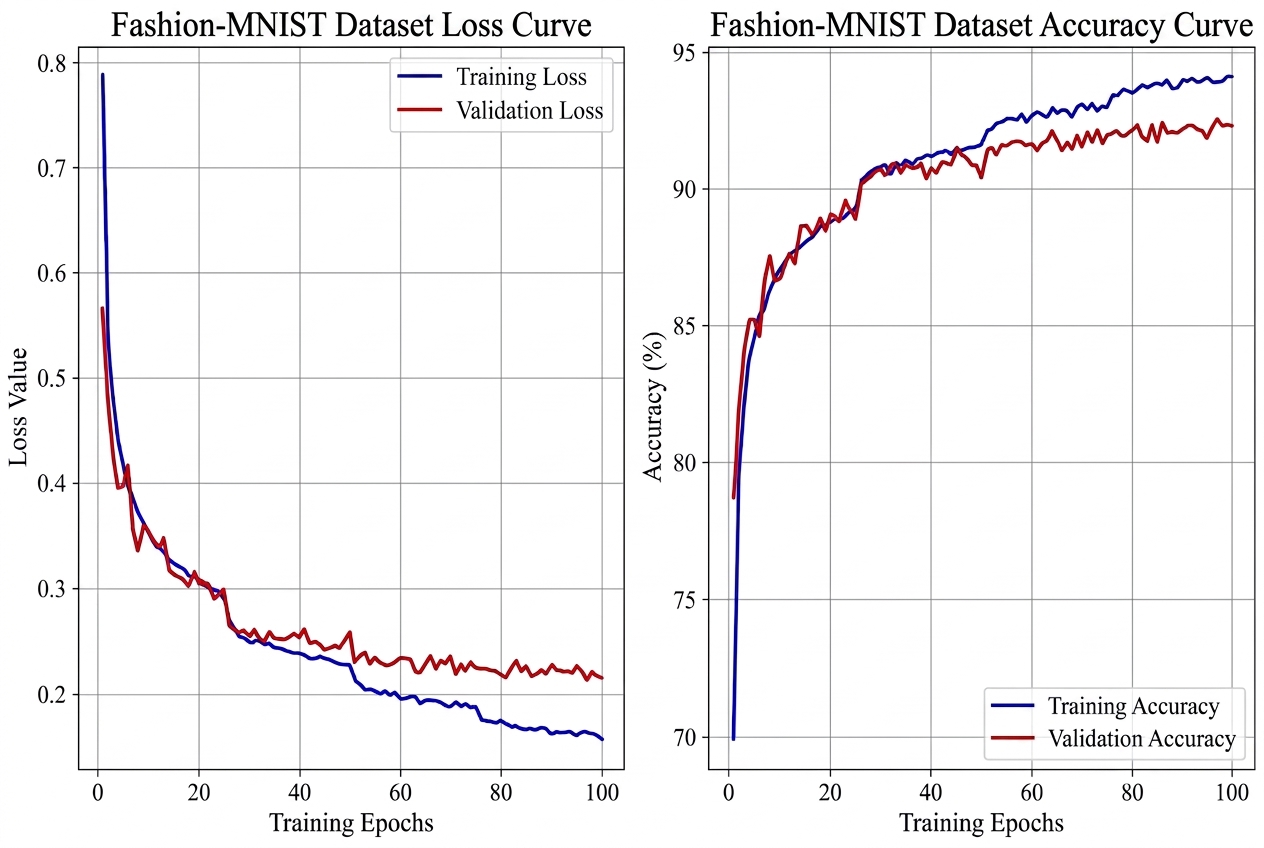}
\caption{Training curves of MCNN-QMTE on Fashion-MNIST dataset including loss and accuracy curves for both training and validation sets within 100 training epochs.}
\label{fig:Fashion-MNIST_training_curves}
\end{figure}

\begin{figure}[!t]
\centering
\includegraphics[width=1.0\linewidth]{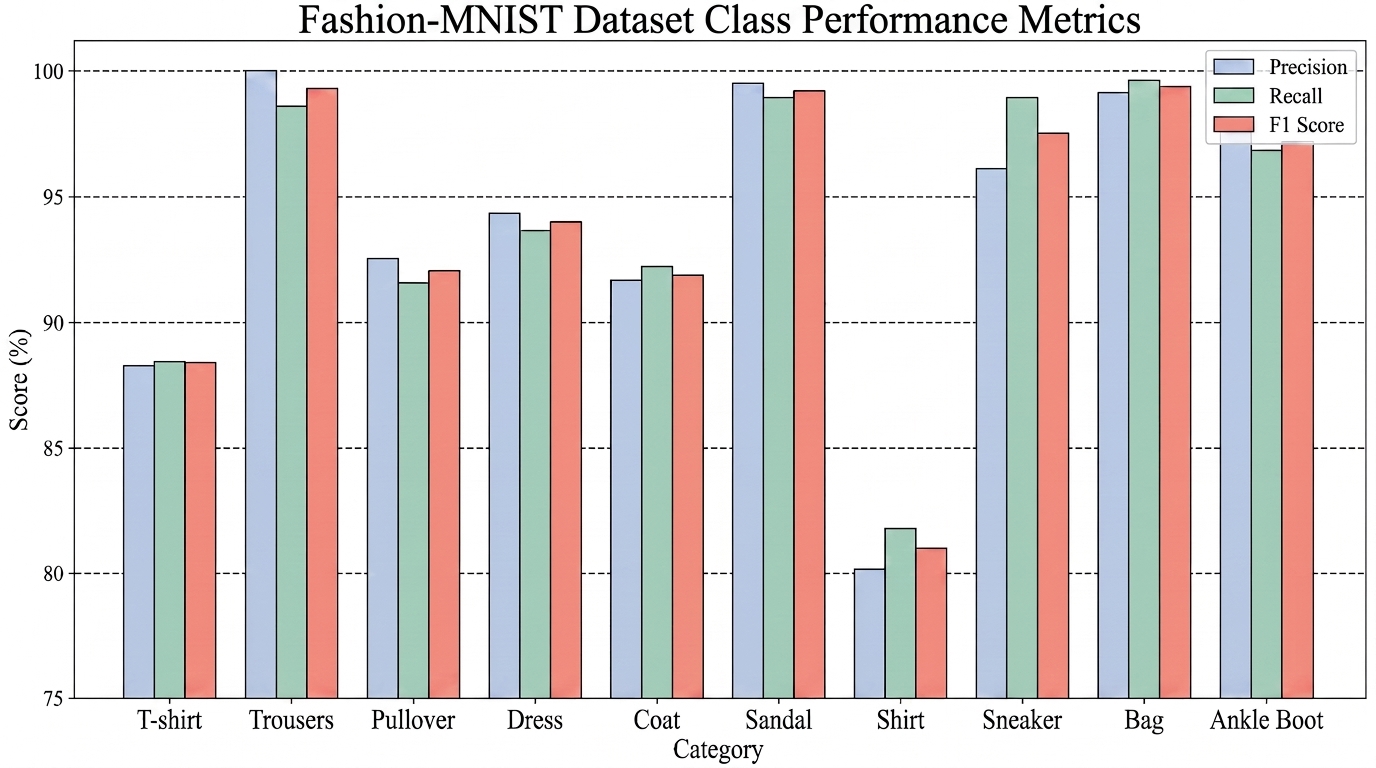}
\caption{Per-class performance metrics of MCNN-QMTE on Fashion-MNIST dataset plot precision, recall, and F1-score for all ten clothing categories.}
\label{fig:Fashion-MNIST_class_performance}
\end{figure}

It can be seen from Fig. \ref{fig:Fashion-MNIST_training_curves} that the validation accuracy reaches the highest value of 94.36\% at the 97th epoch when MCNN-QMTE is trained for 100 epochs on Fashion-MNIST dataset. Compared with MNIST dataset, MCNN-QMTE converges more slowly, which reflects that the clothing image classification task is more challenging. In addition, the downward trends of the training loss and validation loss tend to be stable, where the gap between the training accuracy and validation accuracy is only about 5 percentage points. This indicates that MCNN-QMTE has moderate generalization ability.The detailed quantitative evaluation metrics are presented in Table \ref{tab:Fashion-MNIST_class_metrics} and the corresponding visualization is illustrated in Fig. \ref{fig:Fashion-MNIST_class_performance}.

\begin{table}[!t]
\centering
\caption{Detailed performance metrics of MCNN-QMTE for each class on Fashion-MNIST dataset}
\label{tab:Fashion-MNIST_class_metrics}

\renewcommand{\arraystretch}{1.25}

\begin{tabular*}{\linewidth}{@{\extracolsep{\fill}}ccccc}
\hline\hline
\textbf{Class} & \textbf{Precision} & \textbf{Recall} & \textbf{F1-Score} & \textbf{\(N\)} \\
\hline
T-shirt    & 87.91\% & 88.00\% & 87.96\% & 1000 \\
Trouser    & 99.80\% & 98.40\% & 99.09\% & 1000 \\
Pullover   & 92.32\% & 91.40\% & 91.86\% & 1000 \\
Dress      & 94.06\% & 93.40\% & 93.73\% & 1000 \\
Coat       & 91.45\% & 92.00\% & 91.72\% & 1000 \\
Sandal     & 99.20\% & 98.60\% & 98.90\% & 1000 \\
Shirt      & 86.50\% & 87.00\% & 86.75\% & 1000 \\
Sneaker    & 95.82\% & 98.60\% & 97.19\% & 1000 \\
Bag        & 98.81\% & 99.30\% & 99.05\% & 1000 \\
Ankle boot & 98.16\% & 95.90\% & 97.02\% & 1000 \\
\hline\hline
\end{tabular*}
\end{table}

\begin{figure}[!t]
\centering
\includegraphics[width=1.0\linewidth]{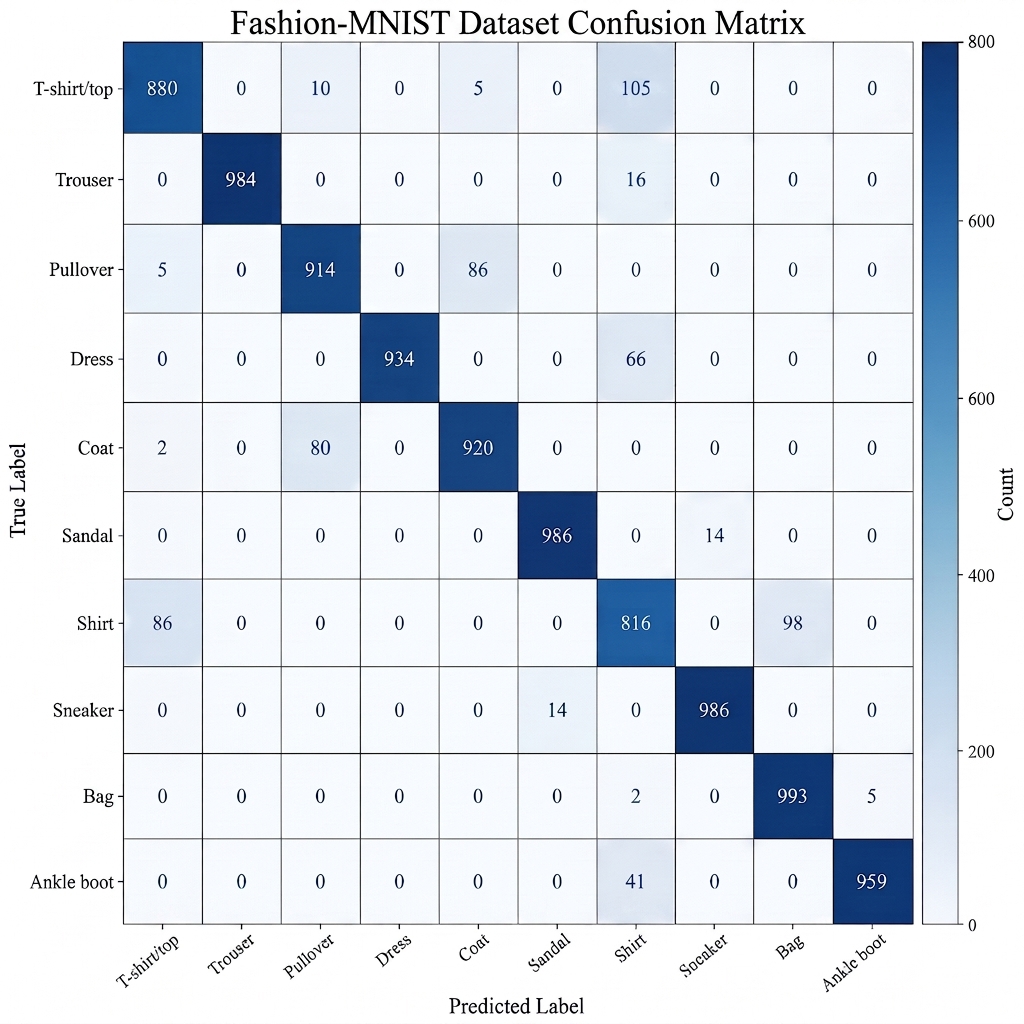}
\caption{Confusion matrix of MCNN-QMTE on Fashion-MNIST dataset. Rows stand for true clothing categories and columns represent predicted categories.}
\label{fig:Fashion-MNIST_confusion_matrix}
\end{figure}

Referring to Fig. \ref{fig:Fashion-MNIST_confusion_matrix}, there is some confusion between Shirt and T-shirt. Meanwhile, moderate mutual confusion exists among pullovers, coats and shirts. In contrast, categories achieve very high classification accuracy with almost no misclassifications such as trousers, sandals, sneakers, and bags. These results indicate that MCNN-QMTE performs excellently on categories with distinct visual features, but there is still room for improvement in distinguishing visually similar categories.

\subsubsection{Detailed Results on CIFAR-10 Dataset}

\begin{figure}[!t]
\centering
\includegraphics[width=1.0\linewidth]{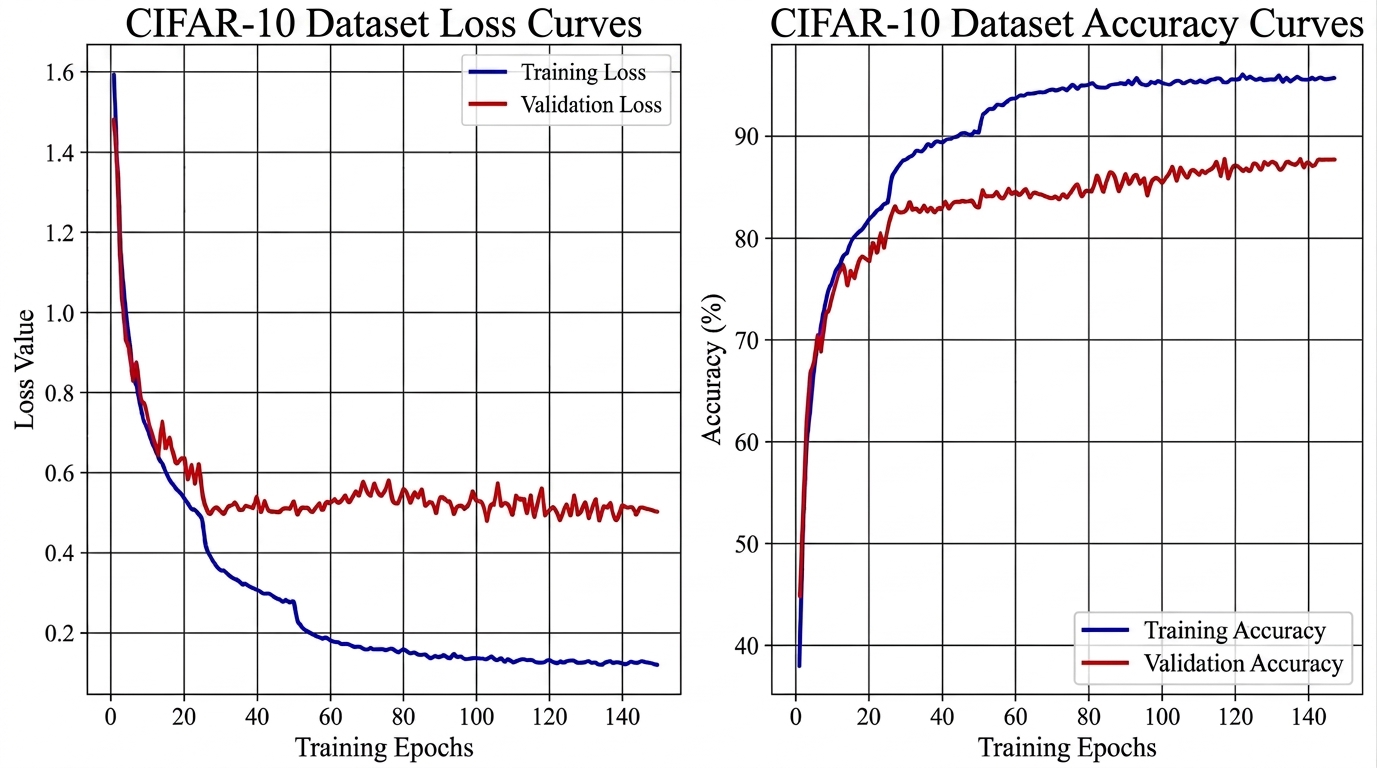}
\caption{Training curves of MCNN-QMTE on CIFAR-10 dataset including loss and accuracy curves for both training and validation sets within 150 training epochs.}
\label{fig:cifar10_training_curves}
\end{figure}

Fig. \ref{fig:cifar10_training_curves} shows that the validation accuracy reaches its highest value of 87.73\% at the 120th epoch when MCNN-QMTE is trained for 150 epochs on CIFAR-10 dataset. The gap between training accuracy and validation accuracy is approximately 8.5 percentage points, which indicates that MCNN-QMTE possesses average generalization ability without severe overfitting. The training loss and validation loss decrease steadily, demonstrating that MCNN-QMTE has good learning ability on the complex and natural image classification task.

\begin{figure}[!t]
\centering
\includegraphics[width=1.0\linewidth]{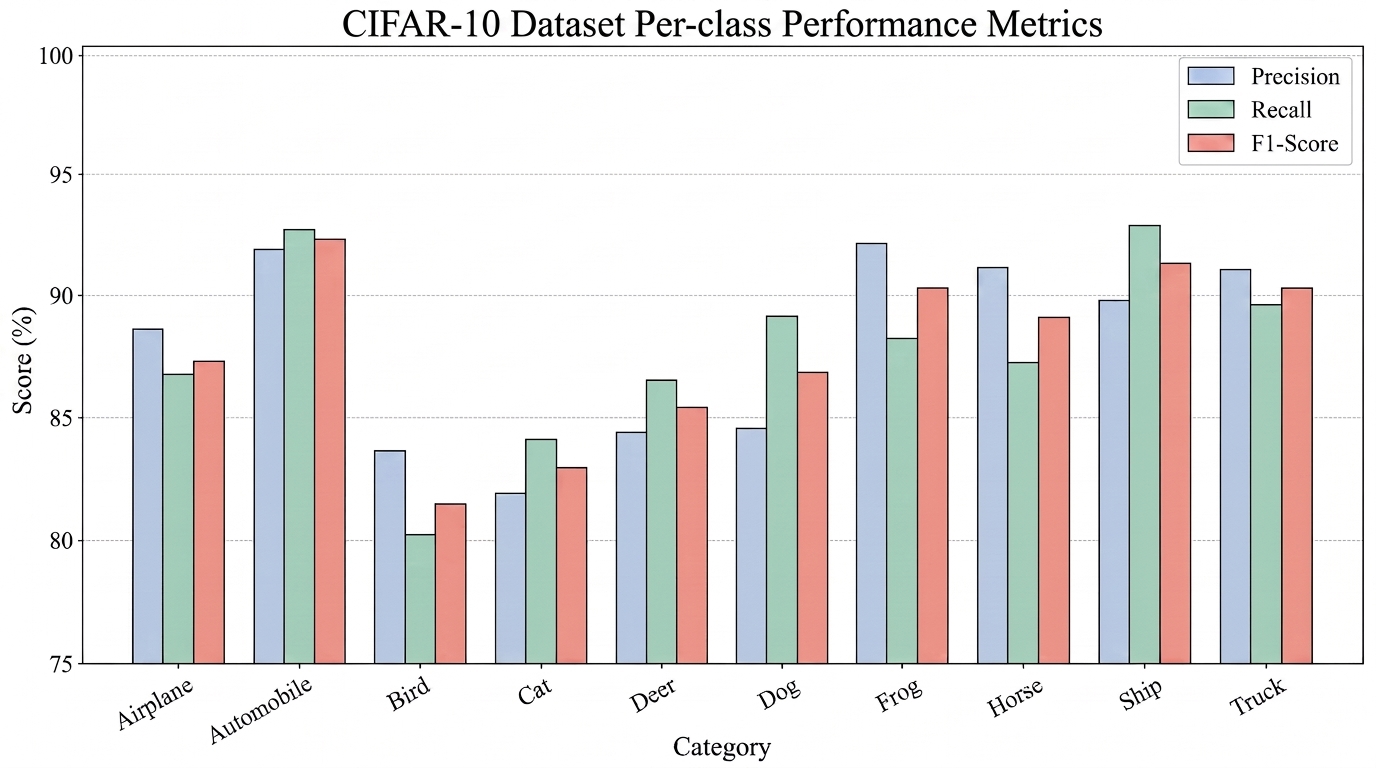}
\caption{Per-class performance metrics of MCNN-QMTE on CIFAR-10 dataset show precision, recall, and F1-score of all ten natural image categories.}
\label{fig:cifar10_class_performance}
\end{figure}

In Fig. \ref{fig:cifar10_class_performance} and Table \ref{tab:cifar10_class_metrics}, the performance of MCNN-QMTE on CIFAR-10 dataset exhibits the following characteristics. The categories ship and automobile achieve the best performance with recall rates of 92.9\% and 92.7\%. The cat category shows relatively weaker performance with a recall rate of 84.1\%, which is attributed to the high visual similarity between cats and dogs. The categories also perform excellently with F1-scores exceeding 88\% such as frog, horse, and truck.

\begin{figure}[!t]
\centering
\includegraphics[width=1.0\linewidth]{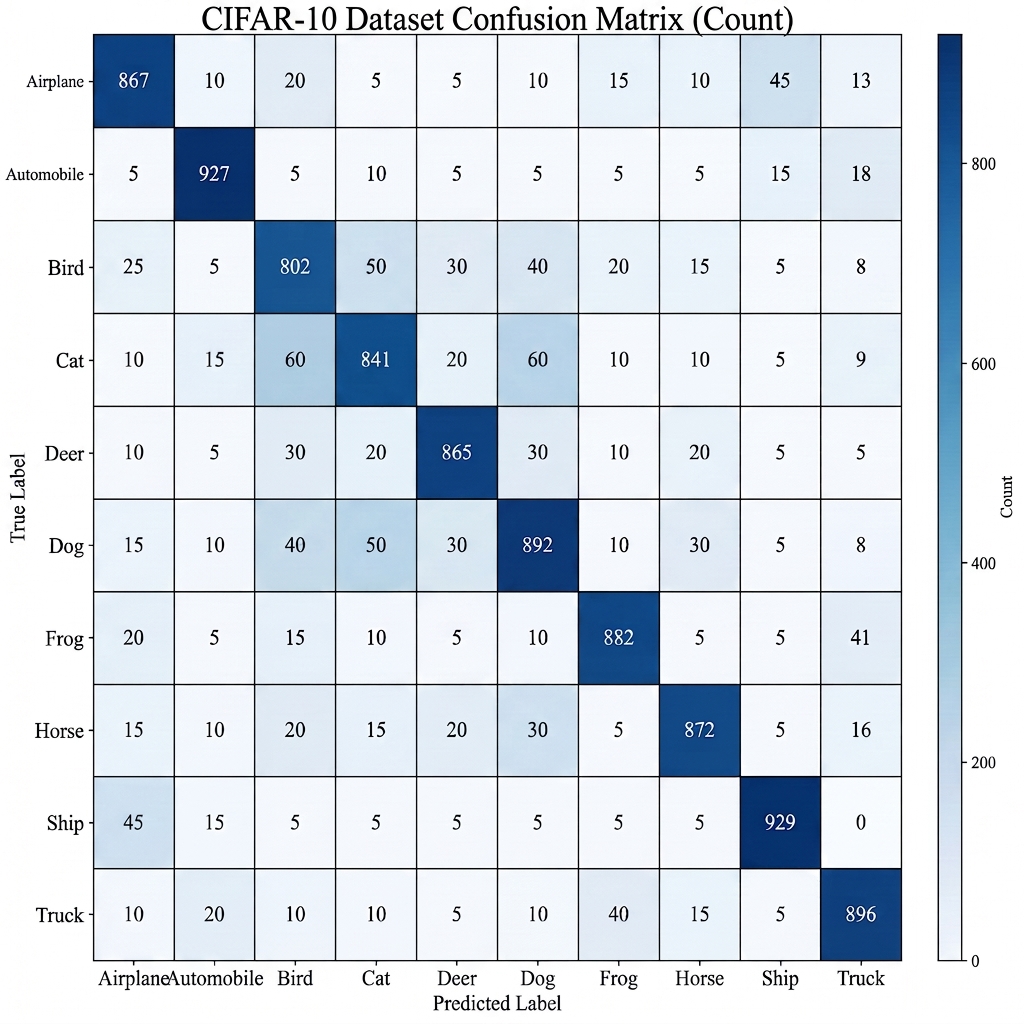}
\caption{Confusion matrix of MCNN-QMTE on CIFAR-10 dataset. Rows represent real object labels and columns correspond to predicted categories.}
\label{fig:cifar10_confusion_matrix}
\end{figure}

The confusion matrix in Fig. \ref{fig:cifar10_confusion_matrix} shows that there is a significant amount of confusion between cat and dog. Sixty cats are misclassified as dogs and fifty dogs are mistaken for cats. There is also some confusion between deer and horses due to their morphological similarities. There are forty-five misclassifications between airplane and ship, which may be due to the similarities of their outlines when viewed from certain angles. The diagonal values for categories are significantly higher than those at other positions such as automobile, frog, and ship, indicating accurate classification. Overall, the misclassifications on CIFAR-10 dataset are primarily concentrated among pairs of visually similar categories, which is an inherent challenge in natural image classification tasks.

\begin{table}[!t]
\centering
\caption{Detailed performance metrics of MCNN-QMTE for each class on CIFAR-10 dataset}
\label{tab:cifar10_class_metrics}

\renewcommand{\arraystretch}{1.25}

\begin{tabular*}{\linewidth}{@{\extracolsep{\fill}}ccccc}
\hline\hline
\textbf{Class} & \textbf{Precision} & \textbf{Recall} & \textbf{F1-Score} & \textbf{\(N\)} \\
\hline
airplane   & 87.84\% & 86.70\% & 87.27\% & 1000 \\
automobile & 91.96\% & 92.70\% & 92.33\% & 1000 \\
bird       & 82.85\% & 80.20\% & 81.50\% & 1000 \\
cat        & 81.81\% & 84.10\% & 82.94\% & 1000 \\
deer       & 84.39\% & 86.50\% & 85.43\% & 1000 \\
dog        & 84.55\% & 89.20\% & 86.81\% & 1000 \\
frog       & 92.45\% & 88.20\% & 90.28\% & 1000 \\
horse      & 91.12\% & 87.20\% & 89.12\% & 1000 \\
ship       & 89.85\% & 92.90\% & 91.35\% & 1000 \\
truck      & 91.06\% & 89.60\% & 90.32\% & 1000 \\
\hline\hline
\end{tabular*}
\end{table}

\subsection{Comparative Experiments and Result Analysis}

To objectively verify the effectiveness and superiority of MCNN-QMTE, this section compares with representative hybrid quantum-classical architectures, classical convolutional neural networks, and traditional machine learning models. The detailed experimental results are shown in Table \ref{tab:model_comparison}.

\begin{table*}[!t]
\centering
\caption{Performance comparisons between MCNN-QMTE and the existing models}
\label{tab:model_comparison}

\begin{tabular*}{\textwidth}{@{\extracolsep{\fill}} c c c c c @{}}
\hline\hline
\textbf{Dataset} & \textbf{Model} & \textbf{Type} & \textbf{Accuracy} & \textbf{Improvement}\\ 
\hline
MNIST & HQNN-PQCs \cite{ref8} & Hybrid Quantum-Classical & 99.21\% & +0.30\% \\
MNIST & QEEN (CNOT+Rz) \cite{ref21} & Hybrid Quantum-Classical & 99.11\% & +0.40\% \\
MNIST & QDCNN \cite{ref6} & Quantum Deep CNN & 98.97\% & +0.54\% \\
MNIST & CNN+DropConnect \cite{ref31} & Classical CNN & 98.88\% & +0.63\% \\
MNIST & \textbf{MCNN-QMTE} & Hybrid Quantum-Classical & \textbf{99.51\%} & - \\
\hline
Fashion-MNIST & QEEN (CNOT+Rz) \cite{ref21} & Hybrid Quantum-Classical & 92.70\% & +1.66\% \\
Fashion-MNIST & QA-HFNN \cite{ref14} & Hybrid Quantum-Classical & 90.70\% & +3.66\% \\
Fashion-MNIST & SVC \cite{ref47} & Traditional ML & 89.70\% & +4.66\% \\
Fashion-MNIST & QRF/QDRF \cite{ref32} & Quantum Random Features & 89.30\% & +5.06\% \\
Fashion-MNIST & q-CNN \cite{ref25} & Quantum-Inspired CNN & 89.00\% & +5.36\% \\
Fashion-MNIST & \textbf{MCNN-QMTE} & Hybrid Quantum-Classical & \textbf{94.36\%} & - \\
\hline
CIFAR-10 & QEEN (CNOT+Rz) \cite{ref21} & Hybrid Quantum-Classical & 85.73\% & +2.00\% \\
CIFAR-10 & LCQHNN \cite{ref22} & Lightweight Hybrid Quantum-Classical & 85.55\% & +2.18\% \\
CIFAR-10 & HQNN-PQCs \cite{ref8} & Hybrid Quantum-Classical & 82.00\% & +5.73\% \\
CIFAR-10 & CNN+DropConnect \cite{ref31} & Classical CNN & 81.30\% & +6.43\% \\
CIFAR-10 & \textbf{MCNN-QMTE} & Hybrid Quantum-Classical & \textbf{87.73\%} & - \\
\hline\hline
\end{tabular*}

\end{table*}

MCNN-QMTE achieves an accuracy of 99.51\% on MNIST dataset. It surpasses QDCNN by 0.54\%, which verifies the superiority of quantum tree-based encoding for extracting fine structural features. Compared to HQNN-PQCs, MCNN-QMTE improves accuracy by 0.3\% and validates the effectiveness of multi-scale convolution and quantum encoding. MCNN-QMTE achieves accuracy improvements of 0.63\% and 0.40\% over CNN+DropConnect and QEEN, highlighting the advantages of a hybrid architecture that integrates quantum-enhanced features with classically extracted features.

MCNN-QMTE achieves an accuracy of 94.36\% on Fashion-MNIST dataset. MCNN-QMTE improves accuracy by 5.06\% over QRF/QDRF and 5.36\% over q-CNN, suggesting that fixed quantum features and tensor-network-based quantum convolution have limited representational ability on complex textured images. MCNN-QMTE surpasses SVC by 4.66\%, which highlights the benefits of integrating deep learning with quantum computing. MCNN-QMTE outperforms QEEN by 1.66\%, demonstrating its effectiveness on clothing images with similar categories and complex textures. This indicates that the discriminative ability and robustness of the features have been enhanced \cite{ref47}. With an accuracy improvement of 3.66\% over QA-HFNN, MCNN-QMTE confirms stronger representational abilities when it comes to extracting spatial image features.

MCNN-QMTE achieves an accuracy of 87.73\% on CIFAR-10 dataset. MCNN-QMTE delivers 5.73\% and 6.43\% accuracy gains over HQNN-PQCs and CNN+DropConnect, showing the power of multi-scale convolution and quantum-enhanced features under complex conditions. MCNN-QMTE improves accuracy by 2.18\% over LCQHNN and 2.00\% over QEEN, which highlights superior feature representation and generalization while maintaining strong compatibility with NISQ devices for complex visual classification tasks.

\subsection{Ablation Experiment}

To investigate the impact of MCNN and QMTE on classification accuracy, we conduct ablation studies by comparing results with and without these two models. This section uses a classic single-scale convolutional neural network as the baseline model \cite{ref49}. Table \ref{tab:ablation} shows the performance of different model variants on three datasets.

\begin{table*}[!t]
\centering
\caption{Ablation study results}
\label{tab:ablation}
\renewcommand{\arraystretch}{1.3}
\begin{tabular*}{\textwidth}{@{\extracolsep{\fill}} c c c c c c}
\hline\hline
\textbf{Model Variant} & \textbf{QMTE} & \textbf{MCNN} & \textbf{MNIST} & \textbf{Fashion-MNIST} & \textbf{CIFAR-10}\\
\hline
Baseline single-scale CNN \cite{ref49} & \texttimes & \texttimes & 98.90\% & 90.00\% & 82.10\% \\
Baseline CNN + MCNN & \texttimes & \checkmark & 98.92\% & 92.05\% & 84.37\% \\
Baseline CNN + QMTE & \checkmark & \texttimes & 98.87\% & 91.88\% & 83.91\% \\
\textbf{MCNN-QMTE} & \checkmark & \checkmark & \textbf{99.51\%} & \textbf{94.36\%} & \textbf{87.73\%} \\ 
\hline\hline
\end{tabular*} 
\end{table*}

The MCNN achieves performance improvement over the baseline single-scale CNNs, with classification accuracy gains of 0.02\%, 2.05\%, and 2.27\% on three datasets. Experimental results show that this module is particularly effective in handling complex and natural image tasks with substantial scale variations, which effectively alleviates the feature representation limitations caused by the scale sensitivity of single-scale convolutions. This provides a more discriminative and robust classical feature representation for the subsequent quantum encoding stage.

The QMTE significantly enhances representational ability, boosting classification accuracy by 1.88\% on Fashion-MNIST and 1.81\% on CIFAR-10. The results demonstrate that this module effectively improves the representational ability of high-dimensional features. It is worth noting that on datasets where classification accuracy has nearly saturated, the improvement offered by this quantum module alone is limited. The core advantage of this quantum module primarily lies in collaborative modeling with the MCNN.

With both modules enabled, MCNN-QMTE achieves classification accuracies of 99.51\%, 94.36\%, and 87.73\% on the three benchmark datasets. These results far exceed the linear sum of their individual contributions, indicating a nonlinear synergistic effect. This suggests that the two modules are deeply complementary in feature extraction and representation learning, which jointly enhance the ability to capture both multi-scale structures and high-dimensional semantic information of this model.

\subsection{Advantages of the Lightweight Design for NISQ Devices}

MCNN-QMTE adopts a shallow quantum circuit and a streamlined qubit configuration, which demonstrates excellent compatibility with NISQ hardware. Moreover, MCNN-QMTE performs only a single quantum circuit invocation during the global feature extraction stage, which avoids the compounded resource overhead associated with multiple rounds of quantum computation. Existing hybrid quantum-classical models adopt pixel-wise independent quantum processing schemes and incur high resource costs, which is exemplified by quantum graph convolution architectures for spatiotemporal prediction tasks \cite{ref48,ref50}. Comparative experiments show that MCNN-QMTE significantly reduces the frequency of quantum circuit execution, achieving a superior balance among representation ability, computational efficiency and hardware feasibility.

\begin{figure}[!t]
  \centering
  \includegraphics[width=1.0\linewidth]{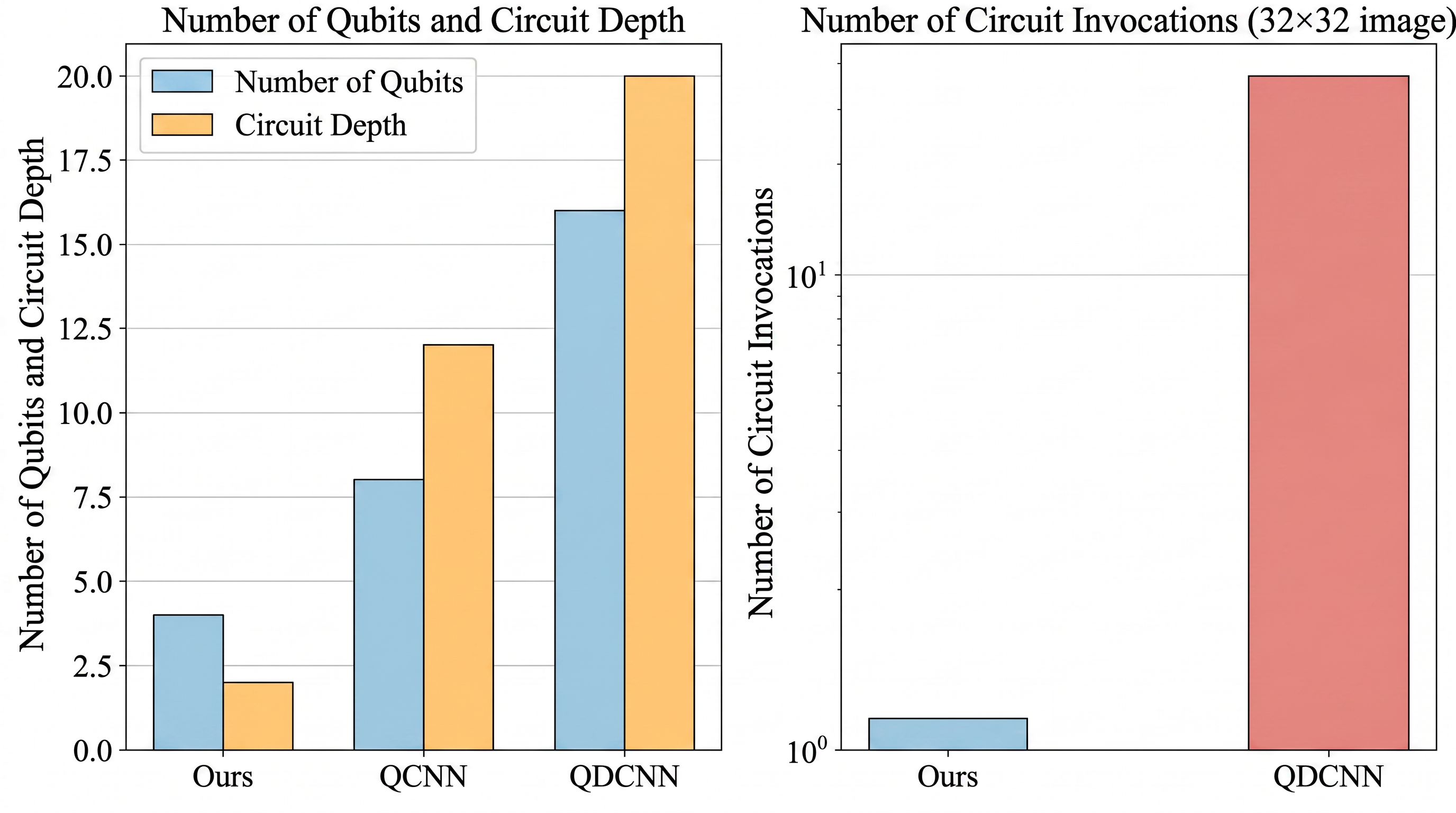} 
  \caption{Comparisons of quantum resource overhead metrics between MCNN-QMTE and other quantum neural network baselines demonstrate significant reductions in quantum hardware consumption for the model.}
  \label{fig:resource_efficiency}
\end{figure}

As shown in Fig. \ref{fig:resource_efficiency}, MCNN-QMTE exhibits clear advantages in terms of quantum resource requirements and circuit call efficiencies. MCNN-QMTE adopts a global feature-level quantum processing strategy, in contrast to QDCNN with a quantum circuit executed at every pixel location. This reduces the number of quantum circuit invocations to approximately 28 times per 32×32 image, which significantly improves computational efficiency.

\section{CONCLUSION}
\label{sec:conclusion}
We proposed a MCNN-QMTE model to enhance image feature extraction and representation capabilities more effectively. This model designs a quantum multi-depth tree-structured encoding strategy capable of simultaneously constructing binary tree structures with different depths and effectively integrating with multiscale convolutional neural networks. Experimental results demonstrate that MCNN-QMTE outperforms existing comparison models in terms of classification performance. Ablation experiments validate the effectiveness of both the QMTE and the MCNN, as well as the performance gains resulting from their synergistic interaction. Furthermore, owing to its shallow circuit design and low qubit consumption, this model substantially reduces the number of quantum circuit invocations, making it highly adaptable to NISQ devices. Future work will focus on incorporating more qubits and deepening the tree structure, while optimizing the entanglement gate topology to further enhance model robustness against noise.

\begin{acknowledgments}
This work is supported by the Beijing Natural Science Foundation (Grant No. 9242003), the Natural Science Foundation of Chongqing, China (Grant No. CSTB2023N-SCQ-MSX0391), the National Statistical Science Research Project (No. 2025LZ020), the Youth Project of the Lianyungang Basic Research Program (Grant No. JCYJ2523), the Postgraduate Research and Practice Innovation Program of Jiangsu Province (Grant No. 26CXJH6480), the Haizhou Bay Talent Innovation Program of Jiangsu Ocean University (Grant No. KQ25062), and the Postgraduate Research and Practice Innovation Program of Jiangsu Ocean University (Grant No. KYCX2026-61).
\end{acknowledgments}

\nocite{*}

\bibliography{apssamp}

\end{document}